\documentclass[11pt]{article}

\usepackage{amsmath,amssymb,amsthm}

\usepackage{fullpage} % (optional alternative: geometry)

\usepackage{tikz}
\usetikzlibrary{calc,positioning}

\usepackage{enumerate} % keep if you use \begin{enumerate}[(i)] etc.
\usepackage{titlesec}  % keep only if you actually customize headings
\usepackage{xcolor}
\usepackage{todonotes}
\usepackage{relsize}
\usepackage{comment}
\usepackage{csquotes}

\usepackage{url} % or \usepackage{xurl} if you have it (better URL line breaks)
\usepackage[hidelinks]{hyperref}
\usepackage[nameinlink,noabbrev]{cleveref}
\theoremstyle{plain}
\newtheorem{theorem}{Theorem}[section]

\newtheorem{conjecture}[theorem]{Conjecture}

\theoremstyle{definition}
\newtheorem{definition}[theorem]{Definition}
\newtheorem{question}[theorem]{Question}

\theoremstyle{remark}

\DeclareMathAccent{\widehat}{\mathord}{largesymbols}{"62}
\newcommand{\etal}{{et al.}}
\title{Beyond Theorem-Proving: How Hard Are Mathematical Conjectures for AI?}
\author{
Ryan Alweiss
\thanks{Department of Pure Mathematics and Mathematical Statistics and Trinity College, University of Cambridge.
Email: {\tt ra699@cam.ac.uk}. ORCID ID: 0000-0002-7221-4599.
Research supported by an NSF Mathematical Sciences Postdoctoral Fellowship and a Trinity Junior Research Fellowship.  Also supported by an Iliad Fellowship. }\\
}

\begin{document}
\maketitle

\begin{abstract}
In 2026, the field of mathematics was completely transformed by AI. We believe that the systematic study of AI progress in mathematics will greatly enhance our understanding of both mathematics and AI itself. We make a first attempt at formalizing the AI-difficulty of a conjecture, ask about the distribution of AI-difficulty within and across various fields of pure and applied mathematics, and discuss the difference between problems that need a stronger model and problems that need only more compute. Since mathematics is one of the most reliable benchmarks of AI progress, we expect this study to have applications well beyond mathematics, in particular to the study of AI progress more generally. Importantly, it gives human mathematical expertise a role to play in understanding AI.
\end{abstract}

\section{Introduction}\label{section:introduction}

$2026$ has been the year of transformative AI progress in mathematics. At the start of the year, models were just beginning to solve their first Erd\H{o}s problems. By the end of November, solutions to the Navier--Stokes problem \cite{ns}, the Riemann Hypothesis together with its analogue for Dirichlet $L$-functions \cite{taoblog}, and $VP \neq VNP$ \cite{vpvnp, vpvnpoai} had all been announced, each with a Lean formalization.\footnote{The term \enquote{GRH} is used inconsistently in the literature. What has been announced is the Riemann Hypothesis (RH) for the Riemann zeta function and for Dirichlet $L$-functions. As Andrew Sutherland pointed out to us, most applications of GRH need more, at a minimum the analogue for $L$-functions of finite-order Hecke characters, which would cover all Dedekind zeta functions, and most results that are conditional on GRH remain conditional.} According to prediction markets, it is now more likely than not that $P$ versus $NP$ will be resolved by the end of $2027$, and there is a real possibility that it will be resolved by the end of $2026$: as of 27 November 2026, the Kalshi market on this question put these chances at about $64\%$ and $25\%$ respectively \cite{kalshi}.

Here we will outline future directions for AI and mathematics. We expect that mathematicians will go beyond theorem-proving, the activity on which they used to spend most of their time, and will instead try to understand the superstructure of mathematics more broadly. We discuss where this might go, and what the applications of this line of inquiry could be outside of mathematics.

What is the nature of proof and progress in mathematics? How is it related to the shape of progress in other fields? What makes a problem difficult for AI, and can a mathematician deliberately write down a problem of a prescribed difficulty? When many famous conjectures are resolved by AI in a short period of time, how much should we take this as a signal of AI progress, and how much does it tell us about the kind of conjectures, mathematical and otherwise, that humans tend to write down? This question has practical applications, since we would like to understand to what extent progress in mathematics heralds progress in other fields. We believe that human mathematical expertise has an important role to play in answering these sorts of questions, and we pose some interesting mathematical and meta-mathematical questions for future study.

A few disclaimers are in order. Not all of the ideas discussed here are completely novel, and we have extensively used Claude and ChatGPT to search for similar ideas in the literature and to credit others where relevant. Furthermore, for obvious reasons many of the concrete examples of conjectures and theorems discussed here come from the areas closer to the author's own research, though we do think, for reasons that we discuss in \cref{section:width}, that it is especially interesting to study how AI thinks about combinatorial questions.

\textbf{AI statement.} The main ideas, conjectures and opinions in this essay are the author's. The author wrote a first draft, parts of which were in note form. Claude (Anthropic) turned that draft into continuous prose, which the author then revised and extended, so a substantial part of the wording originates with Claude. Claude was also used to copyedit later drafts, to check factual claims and references and compile the bibliography, to search for related work, to draft the changes made in response to readers' comments, and to read the data points off the chart in \cite{oai}. Some of the precise formulations, in particular in the definition of AI-difficulty and in the definitions of width and depth, were suggested by Claude, as was the comparison with Levin's $Kt$ complexity. ChatGPT (OpenAI) was asked for feedback on drafts and for help finding related work, and some of its suggestions were adopted; an edited version of the essay that it produced was not used. ChatGPT was also used to run the informal experiments described in \cref{section:difficulty} and to review the answers they produced. The author has checked the text and takes responsibility for its content.

\section{Possible Problems and Hard Problems}\label{section:difficulty}

Over a decade ago, the mathematician and blogger Gil Kalai asked \enquote{\href{https://gilkalai.wordpress.com/2013/05/23/why-is-mathematics-possible/}{Why is mathematics possible?}} \cite{kalai}, attributing this question to David Kazhdan. Kalai pointed out that we know some mathematical statements are undecidable, and that a short statement can have a long and complicated proof or a short proof that is difficult to find. From the complexity-theoretic perspective it is generally believed that $P \neq NP$, and furthermore that many problems in $NP$ require time $2^{n^{\Omega(1)}}$ even in the average case. Given all of this, Kalai noted that it is somewhat surprising that so many open problems can be solved at all. With the recent resolution of many major open problems by AI systems, this question is more relevant than ever. It now seems exceedingly likely that \emph{most}, and possibly almost all, major open problems in mathematics are within reach of AI, and so the First Incompleteness Theorem is \enquote{false in practice}. Certainly some mathematical statements are independent, but it seems that few of our major open problems are.

It is not terribly difficult to write down conjectures that we believe are harder than RH or $P$ versus $NP$. Classic examples are the irrationality of $e+\pi$ or $e\pi$, the normality of $e$ and $\pi$, and whether a power tower of $\pi$'s or of $e$'s can be an integer, either for some height or for a specific height such as $10$. We have a strong intuition that there are no \enquote{unexpected coincidences} here, but a general result seems far out of reach. The Collatz conjecture is perhaps the best candidate for a major open problem which is independent of ZFC. Conway showed that a natural generalization is undecidable \cite{conway}, and intriguingly generalized Collatz-type problems show up very naturally in the computation of Busy Beaver numbers. There are also many conjectures that simply imply $P \neq NP$. A personal favorite is the author's conjecture \cite{katz} that approximate graph coloring for abelian Cayley graphs cannot be solved in polynomial time, which would imply both $P \neq NP$ and a negative answer to Katznelson's Question.

Another class of questions that seems difficult asks for very precise estimates of quantities in extremal combinatorics and computer science. Fine-grained behavior seems hard to pin down. The exponent of matrix multiplication has recently been announced to be $9/4$ \cite{omega}, but is there an algorithm that runs in time at most $10^5 n^{2.26}$, which would have many practical applications? We suspect that this is harder than determining the exponent, because an explicit bound that is useful at realistic sizes has to deal with constants and details that an asymptotic statement can ignore. What is the constant $\lim_{n \to \infty}R(n,n)^{1/n}$ in diagonal Ramsey? Is it rational? Is it computable? Is there an elementary formula for it? Given $n$, is it easy to compute $R(n,n)$, or is this \#P-hard? Is there a formula for $R(n,n)$? Is $\sum_{n=1}^{N}(-1)^{R(n,n)}=o(N)$? Is it $N^{1/2+o(1)}$? The last question is of the same flavor as the question of the normality of $\pi$ and to some extent belongs in the previous category. One can ask similar questions about other Ramsey-type quantities, such as hypergraph Ramsey numbers, the capset problem and its higher-order versions such as the growth rate of $r_4(\mathbb{F}_5^n)$, the Erd\H{o}s--Tur\'an function $r_k(N)$, and the extremal function for sunflowers.

We next introduce our first attempt at formalizing how difficult a mathematical conjecture is for AI. We emphasize that this is probably not the \enquote{right definition}. Placing problems and solvers on a common scale is the subject of item response theory, on which METR's time-horizon work draws \cite{metr}, but as far as we know such a scale has not been written down for open conjectures. We strongly encourage others to come up with robust and interesting definitions of the difficulty of conjectures.

\begin{definition}[AI-difficulty, first attempt]
Fix a family $\mathcal{M}$ of general-purpose models, for instance the frontier GPT models as publicly released over time. We say that a mathematical conjecture $C$ has \emph{AI-difficulty at most $n$} if there is a sequence of conjectures $C= C_n, C_{n-1}, \dots, C_0$, where $C_0$ is the unit distance conjecture and $C_1, \dots, C_{n-1}$ are well-known, such that for every $0 \le k<n$ there exist a model $M \in \mathcal{M}$, trained before any resolution of $C_k$ or $C_{k+1}$ was public, and an amount of test-time compute $T$ for which $M$, given compute $T$, resolves $C_k$ with probability $q$ and resolves $C_{k+1}$ with probability $p$, where $2/3 \ge q>p \ge 1/3$. Thus $C_{k+1}$ is the harder of the two. Here to \emph{resolve} a conjecture means to prove or disprove it. The AI-difficulty of $C$ is the least such $n$, or $\infty$ if there is none.
\end{definition}

In other words, each step in the chain goes to a slightly harder conjecture: there is some model and budget for which neither conjecture is hopeless or trivial, and the earlier one is resolved more often. For example, if some model resolves the unit distance conjecture on $60\%$ of runs and a conjecture $C$ on $40\%$ of runs at the same budget, then $C$ has AI-difficulty at most $1$. For a conjecture easier than the unit distance conjecture, we run the chain downward instead and count the steps as negative. AI-difficulty is defined relative to some given information. By default this is everything known up to the training cutoff of $M$: we have in mind conjectures that are still open, so that $M$ is simply a frontier model of its day. One can also vary the information, for instance by cutting off the training data at an earlier date or by supplying hints, and we return to this in \cref{section:tokenmaxxing} and \cref{section:interpretability}.

Some remarks on this definition are in order. We could just as easily have used Claude in the definition, and it would be interesting to see whether this makes a difference. Probably it does not make a huge one, as there is a general pattern that OpenAI and Anthropic often resolve a conjecture at similar times, as happened with $VP \neq VNP$ \cite{vpvnp, vpvnpoai}. More generally the scale is relative to the family $\mathcal{M}$, and models with a different architecture might order conjectures differently. Perhaps it is more natural to speak of AI-difficulty at a given point in time and with a given amount of compute. One way to do this is to allow in the chain only models released by a date $t$ and compute at most $T_0$. This gives a family of scales, and the definition above is what one gets by removing both restrictions. We also mention that perhaps we want a continuous definition in which the AI-difficulty need not be an integer.

Another issue is that a model may be much better than its predecessor, which makes the comparison difficult, but in principle it should be possible to train intermediate models. There is also a data contamination issue. Once a conjecture has been resolved and the proof has been publicized, later models may have seen the proof. While this can be mitigated to some extent by turning off web search, a more robust solution is to have models with training data cut off at a certain point. We return to this in \cref{section:tokenmaxxing}. We also note that some well-known conjectures might be more rote and token-intensive and depend less on the strength of the model. A good example of such a task is formalizing a very long proof in Lean. It is possible that such a rote task could distort the rankings and create an unexpectedly short chain, and so perhaps we would have to impose some condition on the chains. We discuss this issue further in \cref{section:tokenmaxxing}. Lastly we note that as an artifact of this definition, an experiment can only show that the AI-difficulty of a conjecture is at most some $n$, by exhibiting a chain. It cannot rule out a shorter one. Some kind of average-case version of this definition rather than an existential one would avoid this issue. Again we stress that this definition is only a starting point.

Another possible measure is an Elo rating for conjectures. Given two conjectures $X$ and $Y$, we imagine them as players in a game, and we treat a run of a model $M$ as a competitive survival game between them. We give the model increasing amounts of test-time compute and ask it to work on both problems in parallel. We say that $X$ wins the game if $M$ resolves $Y$ before $X$, and $Y$ wins if $M$ resolves $X$ before $Y$. Again there are potential issues. A lot depends on the distribution of models $M$ that one uses to run the experiment. If the model fails to resolve either conjecture, do we count that as a draw, or just as no contest? As before, rote and token-intensive tasks, such as formalizing a very long proof, could distort the rankings by adding a new dimension, somewhat analogously to how Rafael Nadal might distort the tennis rankings by beating Federer almost every time on clay while having a losing record against him on other surfaces. Of course, this would be extremely interesting to study in its own right, and we discuss it more in \cref{section:tokenmaxxing}, but it raises complications for a one-dimensional ranking.

A different comparison, suggested to us by Abhishek Saha, is with classical measures of the complexity of a proof. These include its length, its Kolmogorov complexity, and its resource-bounded Kolmogorov complexity. The first two describe a proof once it has been found, and as noted above a short proof can be difficult to find. Resource-bounded versions are closer in spirit to AI-difficulty. Levin's $Kt$ complexity of a proof is the minimum, over programs that output it from the statement, of the length of the program plus the logarithm of its running time, and his universal search finds a proof in time roughly $2^{Kt}$ \cite{levin}. One can think of AI-difficulty as a sort of analogue in which the model plays the role of the universal machine. Is the AI-difficulty of a conjecture related to the smallest resource-bounded Kolmogorov complexity of its resolutions? We also mention the question of how difficulty for AI compares to difficulty for humans, which by this point is folklore.

\begin{question}[Folklore]
How does the AI-difficulty of famous mathematical conjectures compare to the human difficulty?
\end{question}

Of course, at this point it is becoming rather difficult to estimate the human difficulty of conjectures, as perhaps you would have to sequester someone and provide them with hints.

\begin{question}
What is the distribution of the AI-difficulty of famous mathematical conjectures, for the definitions above or for another reasonable definition?
\end{question}

One would like to measure this directly: take a list of problems that were open at the start of 2026, for instance some of the Erd\H{o}s problems \cite{fme}, run publicly released models on each of them many times at several compute budgets, and record how often they succeed. We tried this informally, using ChatGPT both to run the attempts and to review the answers. In three runs, five public GPT models (GPT-5.6 Sol and Terra, GPT-6 Astra, and GPT-6.2 Astra and Sol) made $3{,}100$ attempts in total on sets of $50$ Erd\H{o}s problems, at effort settings from low to Ultra. Only one answer passed review, and even that one seems to reflect data contamination. GPT-5.6 Sol derived the answer to Erd\H{o}s problem 371 from the joint Dickman law for consecutive integers, which is the hard part of that problem and was proved only in a manuscript dated September 2026, after that model's release \cite{dickman}. This experiment should be repeated with more compute and different choices of problems and models.

One serious issue is that the internal models in the labs are far stronger than the publicly available models. OpenAI, Anthropic, and Google are in a much stronger position to run these experiments. If the labs published the model, the compute, and the number of failed attempts behind each manuscript they released, one could read off chains in the sense of the definition above, and hence upper bounds on AI-difficulty, without running anything. We return to the question of access in \cref{section:realworld}.

Another very interesting related question is to what extent the AI-difficulty of conjectures is correlated with how famous they are, and relatedly how good humans are at estimating the difficulty of conjectures. We do not know whether the resolution of RH before many of the other Millennium Problems reflects that more compute was thrown at it or that it was just inherently less difficult for AI than the others. Given recent AI progress, it does seem plausible that many famous conjectures are all around the same difficulty, especially if we are in a world with longer AI timelines.

We do not know how the AI-difficulty of the conjectures within reach of the best models has been growing as a function of time. It is not clear how much the recent resolution of many famous conjectures reflects the kinds of questions that humans pose, and the kinds that become famous, and how much it reflects AI progress itself. To what extent does progress in mathematics herald progress in other fields? Given the use of mathematics as an AI benchmark, and the massive uncertainty of AI timelines, we view this as a very important question with many practical applications. There has been some work along these lines: Jenne, Brown, He, and Kvinge \cite{jenne} evaluate models on conjectures sampled at random from recent arXiv papers.

It is certainly possible that we can always write down arbitrarily hard conjectures to stump the AI, but it is also possible that every decidable conjecture posed by humans will be resolved by AI by 2100. We really do not know at what rate AI will resolve our most ambitious conjectures. Nor do we know how well mathematicians, both human and AI, can predict the difficulty of unsolved conjectures. Studying the AI-difficulty of conjectures, and what the distribution looks like, will be an important line of inquiry going forward. We pose one concrete challenge.

\begin{question}
How hard is it to write down a conjecture whose AI-difficulty lies in a prescribed range, say between $50$ and $70$ on our scale?
\end{question}

The numbers here are arbitrary. We do not even know whether the AI-difficulty of RH is closer to $5$ or to $50$, though it would certainly be interesting to find this out. One possibility is that this question is extremely challenging, and at least as difficult as solving the conjectures themselves, though perhaps this is not the case.

We also mention that it is interesting to ask how the AI agents themselves will do on this task. If the AI can just try to solve the conjecture itself, and simulate other AIs, then of course this will give a good estimate of the AI-difficulty. But it would be interesting to see how good AI itself is at estimating the AI-difficulty of conjectures, and whether humans have any intuition that gives us an edge over AIs at this meta-task.

It would be especially impressive if we could pose conjectures of a prescribed difficulty that lies well outside the range of frontier LLMs. It would be extremely interesting to understand what makes some conjecture difficult and other conjectures easy. Perhaps some conjectures have difficulty $\infty$ because they are independent of ZFC,\footnote{AI could settle the status of such a conjecture by proving that it is independent, as Cohen did for the continuum hypothesis. We regard this as resolving a different statement, namely the relative consistency result, which has its own AI-difficulty. Our scale is also relative to a fixed axiom system: a statement independent of ZFC might be decided under additional axioms.} but we expect that this is true of very few of the conjectures we write down. Progress on any of these questions would be welcome.

\section{Width}\label{section:width}

As discussed in the previous section, perhaps the famous conjectures in mathematics all have roughly the same difficulty, in which case mathematics is \enquote{narrow} and to some extent AI progress is not as fast as it appears. On the other hand if this is very much not the case, then this is an update that transformative AI will come sooner. It is an interesting question which subfields of mathematics are \enquote{wide} for AI and which are narrow. If a field that AI has transformed turns out to be wide, then the models have crossed a large range of difficulty quickly. If a field that AI has not yet transformed is wide, then its hardest problems will hold out for longer.

To make this precise, fix a number $N$ and ask specialists in each field to choose $N$ open problems by the same criterion, for instance the $N$ best-known ones. One operationalization of the \emph{width} of the field is the gap between the upper and lower quartiles of the AI-difficulty of these problems. Some fields have more recorded open problems than others, and all else equal the spread between the easiest and the hardest will grow with the number sampled. One could also argue that normalizing for the number of problems is not correct, and in fact fields with more open problems should be considered wider.

As a concrete example, combinatorics was the first field of mathematics to see substantial AI progress, and much of that early progress was on the many conjectures that Erd\H{o}s and others wrote down. The disproof of the unit distance conjecture in May \cite{unitdistance} by a then-internal model was the first major result in all of mathematics to be obtained by an AI system. This does not mean that combinatorics is uniquely easy for AI. Even as of the end of November 2026, many major open problems in combinatorics remain unsolved. We do not yet know whether the polynomial density Hales--Jewett conjecture is true, whether the Erd\H{o}s--Hajnal conjecture is true, whether the union-closed conjecture is true, whether the triangle removal lemma requires tower-type bounds, or whether $R(n,n)>(\sqrt{2}+\delta)^n$ for some $\delta>0$. The sunflower conjecture was resolved only towards the end of November \cite{sunflower}, after OpenAI's October release of several hundred manuscripts and after Navier--Stokes and RH. We suspect that this suggests that combinatorics is wider than many other fields of mathematics, though this could be just because it has many open problems. In general we believe that combinatorics and number theory both seem especially promising for the study of AI-difficulty, since in both it is easy to generate many conjectures with simple statements that plausibly span a wide range of difficulty.

A disclaimer is that the order in which results are announced is relatively weak evidence, since we do not know how much compute went into each of these conjectures, and it is certainly possible that all of them will be resolved soon. 

%Arguably $P$ versus $NP$ is also a combinatorial problem. Until recently it was sometimes regarded as one of the hardest Millennium Problems for AI, because of the known barriers to proving lower bounds \cite{bgs, rr, aw}, though the recent circuit lower bounds have changed some minds \cite{aaronson}.

\begin{question}
What makes a field wider? What makes a field narrower?
\end{question}

It will be very interesting to see which subfields of mathematics are wider and which are narrower. We tend to believe that a field with a few central open problems will be narrower. A good example is harmonic analysis: OpenAI's recent resolution of the local smoothing conjecture \cite{localsmoothing} also led to resolutions of the restriction and Kakeya conjectures, and the Falconer distance conjecture has also been resolved \cite{falconer}. If the central conjectures of a field are closely linked, the resolution of one of them will very likely lead to the resolution of others, and of course this is especially true if there are direct implications between them. It has been suggested by one prominent practitioner that geometric Langlands theory is an example of a very narrow field, in that its easiest problems are much harder than the easiest problems of classical algebraic geometry, but its hardest problems are much easier than the hardest problems there. That remark concerns difficulty for humans, and it would be interesting to know whether the same is true for AI.

Answering this question has important applications. Paul Christiano has discussed whether the AI revolution in mathematics indicates that AI will similarly revolutionize machine learning research, and with it AI progress itself, leading to \enquote{recursive self-improvement} \cite{christiano}. This leads to a useful and important question.

\begin{question}
How wide is applied mathematics? How wide is machine learning? What is the distribution of the AI-difficulty of the problems in these fields?
\end{question}

Perhaps mathematical questions closer to applied mathematics or physics have higher AI-difficulty and higher width. The fine-grained questions of \cref{section:difficulty} give a test case within pure mathematics. A bound such as $10^5 n^{2.26}$ for matrix multiplication is much closer to what a user needs than the exponent $9/4$ is. If such explicit questions turn out to be systematically harder for AI than their asymptotic counterparts, that would be some evidence that real-world problems are harder as well. One reason to expect this is that humans derive much of our intuition about mathematics and physics from the real world, since we have been evolving in the real world for millions of years. Mathematics motivated by the real world often finds applications in more abstract areas. A good example is the development of dynamical systems, which was motivated by physics but has found important applications in combinatorics and number theory. By contrast, AI systems learn mostly from text and other recorded data, with far less direct contact with the outside world.

The answer has profound real-world implications. If the important problems in these more applied fields have higher AI-difficulty and higher width than those of pure mathematics, then progress there will be slower, and this would be a downward update about the pace of AI progress. If the distribution is not much different from that of mathematics, or if these fields have lower AI-difficulty and lower width, then progress will be faster. Measuring this distribution, even roughly, would tell us how much progress to expect in these fields and test the extrapolation Christiano discusses. We also mention that if it is true that progress in pure mathematics is a signal that progress in real-world tasks is coming soon, then we would expect the model's ability to drop off less as we move from pure mathematics to applied mathematics.

We conclude with a final important question, along the same lines.

\begin{question}
How wide is problem-writing and conjecturing? What is the distribution of the AI-difficulty of these tasks compared to problem solving?
\end{question}

One can investigate whether AI can pose open problems that a human would find interesting, or even whether it can pose good math competition problems. We should acknowledge that it is not clear how to measure success here, since there is no analogue of a proof. One possibility is to ask specialists who do not know the source of a problem whether they would want to work on it. We return to this issue in \cref{section:realworld}.

\begin{conjecture}
Writing problems and posing conjectures have high AI-difficulty, and furthermore are very wide.
\end{conjecture}

If AI progress on these sorts of \enquote{taste}-related tasks accelerates, this should update us towards an \enquote{intelligence explosion} happening on a shorter timescale, and indeed towards AI progress in fields like machine learning being faster.

\section{Depth}\label{section:tokenmaxxing}

When we measure how difficult a problem is for AI, there are two parameters to keep in mind: the strength of the model $M$ and the amount of test-time compute $T$ it is given. In the one public chart we know of \cite{oai}, the proportion of open problems solved by a fixed model grows roughly linearly in $\log T$ over the range shown. The same chart gives a first, aggregate look at the trade-off between strength and compute. By our reading of the chart, GPT-6 Astra at its largest budget solved about $17\%$ of the problems, while OpenAI's then-internal model at its smallest budget, roughly twelve times smaller, solved about $26\%$. The internal model's line is also about twice as steep. So over the range shown, a tenfold increase in compute did not make up for the difference between the models.

We have intuitions about which problems are \enquote{deep} or \enquote{interesting} and which require \enquote{new ideas}, but these notions are rather nebulous. We suggest a way to make them more concrete. Fix a problem and ask how much additional compute a weaker model needs in order to match the success probability of a stronger one. If only a little more compute is needed, then compute substitutes for strength, and we would say the problem is \emph{not} deep. As discussed previously in \cref{section:difficulty}, formalizing a known proof is a good example of a task that is not deep: it is token-intensive, and it corresponds to what humans think of as rote. If no feasible amount of compute closes the gap, so that the weaker model fails however long it runs while the stronger one succeeds quickly, then the strength of the model matters more than the number of tokens, and we would say the problem is deep. This corresponds to what humans think of as a problem that needs an idea.

Of course when running such experiments, there are many parameters to specify, and one has to try a range of models on the problem. One simple way to formalize this is to fix a weaker model $M_1$ and a stronger model $M_2$, let $T_i$ be the least amount of compute with which $M_i$ resolves the problem with probability $1/2$, and call $\log(T_1/T_2)$ the \emph{depth} of the problem relative to this pair. We expect that for a deeper problem, the amount of compute necessary for a model to solve it will vary greatly with the strength of the model.

\begin{conjecture}
The notion of depth introduced here corresponds reasonably well to what humans think of as mathematical depth and novelty.
\end{conjecture}

A problem can be hard but shallow, like the formalization of a very long proof. It can also be deep but not especially difficult for frontier models, like a problem that rests on one insightful observation which weaker models never make. It would be very interesting to see which questions are indeed deeper under this kind of metric. We also mention that depth in our sense may correspond a bit more to what mathematicians generally think of as \enquote{novelty} than to what they typically think of as \enquote{depth}. For Hardy \cite[\S 17]{hardy}, the depth of an idea has to do with how far down it lies among the layers of mathematical ideas, though we suspect that this classical notion of depth is related to our notion as well.

One serious issue is that once conjectures are solved, their solutions are in the training data of later models, and so it may be harder to run experiments with them and to determine how deep they are. The classic time-cutoff experiment provides one way of rectifying this. Take a model whose training data ends before some result was discovered, and ask it to find the result. Such a setup is great for experiments, since we already know a fair amount about these conjectures, what the eventual proofs looked like, whether they need new ideas, and so on. We suspect that questions that mathematicians agree required a \enquote{new idea} will be higher on our measure of depth, and compute will matter less than model strength for these questions.

Terence Tao has suggested that with AI we may soon prove hundreds or thousands of theorems at a time \cite{taoscale}. A future PhD thesis might contain a huge number of results. In such a thesis, the contribution may not be the individual proofs but an account of how the problems are related: what makes them similar, what makes them different, and why some just needed more compute while others needed a stronger model. Our notion of depth could play an interesting role here.

\begin{question}
Can we write down problems of comparable hardness and varying depth, and problems of comparable depth and varying hardness? When we run them across several models and compute budgets, does the measured trade-off between strength and compute agree with mathematicians' judgments of which problems are novel or deep?
\end{question}

\section{A Word on Interpretability}\label{section:interpretability}

So far we have treated an AI model as a black box. We just record whether it resolves a problem, and how much compute it uses. We would also like to know \emph{how} it does so. Does AI think about mathematics very differently from the way humans do? Does it think differently about everything else? The study of how AIs think in general is an important direction in AI research, with many applications, and we believe the study of how AIs think about mathematics is a step towards this. There are two places to look: at the proofs produced by the model, and inside the model when it is doing mathematics.

Some AI proofs can be easily digested by experts, as happened with the unit distance conjecture \cite{unitdistance}. Others cannot, at least for now. For example, the recent proof of RH currently exists only as an enormous Lean formalization \cite{taoblog}, far too long for any human to read, though people are already starting to digest it. Mathematicians are well placed to compare machine proofs with the human literature. Do they use the same lemmas and the same intermediate objects? Do they find the ideas in the same order? When a problem that resisted humans for decades falls quickly to a model, what was the bottleneck? What were we missing? One possible answer is that AI is less deterred by proof strategies that lead to ugly computations or non-canonical choices, perhaps simply because its speed lets it pursue many strategies where a human must choose the few that look most promising. Gowers has discussed related questions \cite{gowers}.

The second place to look is inside the model itself. Interpretability research tries to understand the internal computations of a neural network. Mathematics is a promising testbed for it, since the tasks are precise and the answers can be easily checked. The difficulty scale gives us information about what to look at first. The problems on which AI-difficulty and human difficulty greatly disagree are the ones on which we expect the model to be doing something different from what we do. Part of this difference will just be that the model has a strong command of the literature, superhuman memory, and so on, but part of it might be that it thinks differently. Human expertise in mathematics and human intuition clearly have a strong role to play here, and we are optimistic about the ability of mathematicians to contribute to interpretability research. One possible experiment is to give a human and some weaker AI model some hints and try to figure out how difficult it is for them to discover an AI proof. What is the AI thinking about mathematics that a human would not be thinking? There are many possible directions here, and many possible uses for human mathematical expertise.

\begin{question}
Do AI systems solve mathematical problems in ways that differ systematically from the ways humans solve them? Can this be seen in the proofs alone?
\end{question}

\section{Beyond Mathematics}\label{section:realworld}

We conclude by discussing the real-world applications of all of this, which we have alluded to throughout the essay, as well as future directions for various stakeholders.

If most of the mathematical problems that humans ask can be solved by AI, we do believe that this is some evidence that most of the problems humans ask in other fields can be solved by AI as well, but we think this evidence is weak. Classical pre-2026 mathematics tests deep abstract reasoning and sustained work on verifiable problems. However, theorem-proving differs from running experiments, working with messy data, or turning a vague need into a well-posed question. These skills are important in many real-world tasks, and will be at the center of post-2026 mathematics. How weak the evidence is depends on how well difficulty in one field predicts difficulty in another, and we believe that this can be measured. We can ask about the \enquote{width} of many fields, not just mathematics and machine learning. One caveat is that our present notion of AI-difficulty needs a clear criterion for when a problem has been solved, and many real-world problems do not have something so concrete.

The study of AI-difficulty has a chance to be more useful to the outside world than pure mathematics usually is! AI companies want to know what their models can do and where to spend compute, and the distinction between what we call depth and mere token count bears heavily on the second question. The broader public, including policymakers and investors, want measurable forecasts of AI progress. Interpreting AI progress in mathematics the right way, and drawing the right lessons from it, will be crucial.

Mathematics is an extremely useful benchmark of AI progress: success can be checked, and there is an abundance of difficult problems. But in order to keep building these benchmarks, we need many people with mathematical expertise. Organizations such as METR measure the length of the software tasks that models can complete \cite{metr}, and benchmarks such as FrontierMath \cite{frontiermath, fme} are a start. We need a mathematical analogue of METR: a sustained effort, led by mathematicians, to measure what models can do in mathematics on a scale that keeps extending upward.

Much current discussion concerns how humans can understand the mathematics that AI produces. This is certainly valuable, and will be part of the work that mathematicians do in the future. It treats mathematics somewhat like one of the humanities, as a body of texts to be read and interpreted. We propose here that we also do mathematics as an experimental science: run experiments on which problems fall, to which models, and at what cost, and then build theories that predict the outcome. Others, notably Terence Tao \cite{taoscale}, have proposed doing mathematics at scale and experimentally in order to learn about mathematical objects. We propose going in the other direction as well: using mathematics as an experimental testbed for learning about AI.

A word of caution. We are somewhat skeptical of approaches to AI safety that hope to prove a theorem, or to solve a game-theoretic model, from which it would follow that AI is safe. It is not clear that a toy model in which such a theorem can be proved reflects reality. The real world is messy, and we suspect that the superstructure of mathematics itself is messy.

Finally, we believe it is vitally important for mathematicians to have access to powerful models and compute. A serious challenge is the possibility that mathematics research can be done only in the major labs with access to internal compute. We expect that mathematicians will develop powerful open models, as in the Open Math Model initiative of SAIR, the foundation that Tao co-founded \cite{sair}, to prevent the monopolization of compute inside the labs. We also believe that mathematicians need to make it clear to all stakeholders that AI-enabled \enquote{experimental mathematics} will have many practical applications.

\section{Acknowledgments}

We thank Terence Tao for an insightful and prescient 2024 conversation about AI and mathematics progress at Tim Gowers' 60th birthday conference.

We thank the AI systems described in the AI statement. We also thank Noga Alon, Omri Ben-Eliezer, Ronen Eldan, Noah Kravitz, Abhishek Saha, Will Sawin, Mark Sellke, Jonah Sinick, Andrew Sutherland, and Yuval Wigderson for comments on a draft of this essay.

\end{document}